\documentclass{article}
\usepackage{microtype,graphicx,subcaption,booktabs,multirow}
\usepackage[hyperfootnotes=false]{hyperref}

\usepackage[preprint]{icml2027}
\usepackage{amsmath,amssymb,mathtools,amsthm,xurl}
\usepackage{courier}
\icmltitlerunning{The Watermelon Game: Can Looped Transformers Compose What They Learn Apart?}

\begin{document}
\twocolumn[
  \icmltitle{The Watermelon Game:\texorpdfstring{\\}{ }Can Looped Transformers Compose What They Learn Apart?}
  \begin{icmlauthorlist}
    \icmlauthor{Jiaheng Chen}{inst1}
  \end{icmlauthorlist}
  \icmlaffiliation{inst1}{Harbin Institute of Technology, Shenzhen, China}
  \icmlcorrespondingauthor{Jiaheng Chen}{jiac41752@gmail.com}
  \icmlkeywords{Looped Transformers, Native Latent Communication, Cognitive Composability}
  \vskip 0.3in
]
\printAffiliationsAndNotice{}

\begin{abstract}
Latent communication enables language models to reason together by exchanging internal representations. \emph{Thinking is Talking} (TiT) showed that instances of a looped Transformer with identical weights can exchange hidden states at recurrent boundaries without additional training or alignment. Can models still share computation as they independently acquire different skills? We study the \emph{cognitive composability} of independently specialized models. Specialists fine-tuned separately from a common checkpoint retain a shared communication interface despite substantial representational drift. Across four benchmarks, they approach full-depth ensemble accuracy at roughly half the estimated inference FLOPs. We also uncover a functional distinction between contextual and parametric knowledge. A receiver can use a fact supplied in the sender's context yet fail to use the same fact retrieved from the sender's weights, even when the sender decodes it correctly. Converting intermediate predictions into input embeddings through the vocabulary enables two specialists to solve problems that require facts learned separately by each. These findings suggest a new path toward scaling intelligence beyond the limits of a single training run.
\end{abstract}

\suppressfloats[t]
\begin{figure}[t]
\centering
\includegraphics[width=0.85\linewidth]{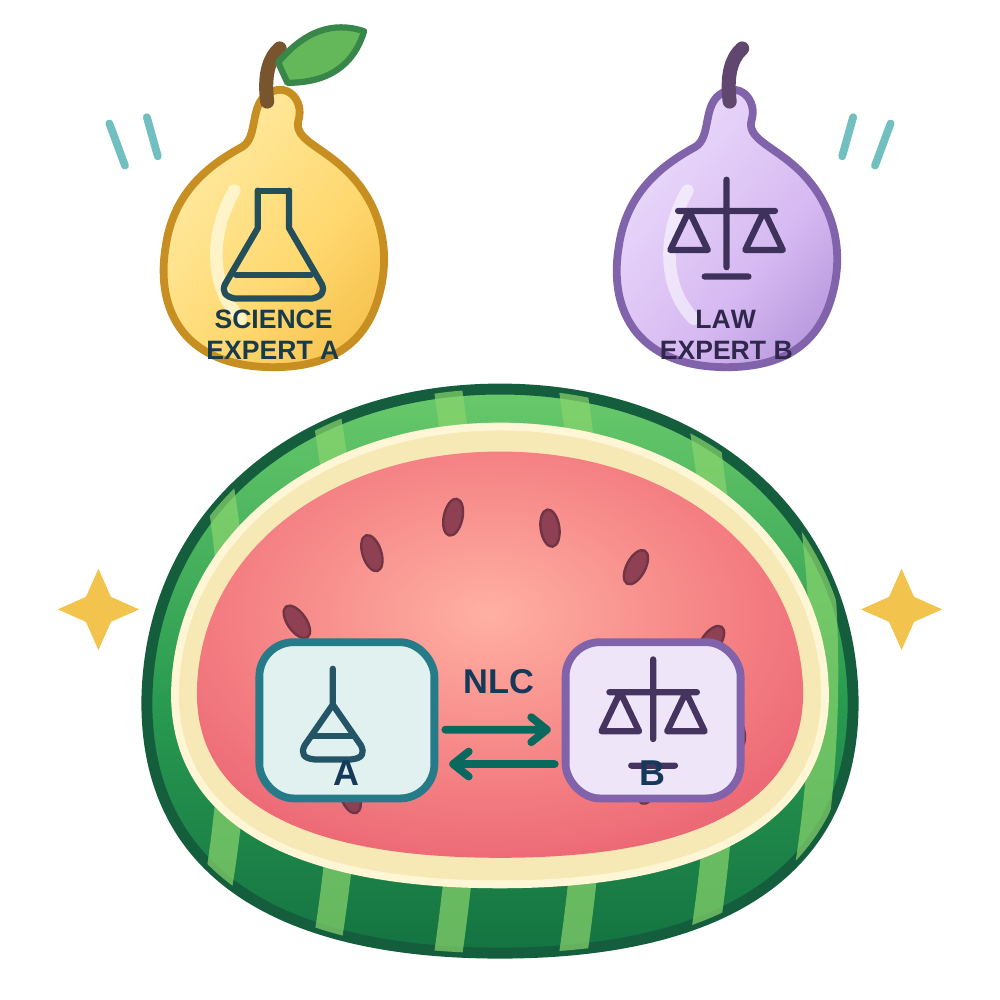}
\caption{\textbf{The Watermelon Game.} Two specialists trained independently on science and law form a single inference system. They exchange hidden states through native latent communication (NLC) while keeping their weights separate.}
\label{fig:overview}
\end{figure}

\section{Introduction}
\label{sec:intro}

Domain-specific post-training can equip language models with expertise in mathematics, programming, medicine, and law \citep{luo2023wizardmath,luo2023wizardcoder,han2023medalpaca,huang2023lawyer}. Even models fine-tuned independently from the same checkpoint can acquire complementary skills \citep{yu2023dare}. These skills reside in separate sets of weights. How can we draw on them across tasks and combine them within a single problem while allowing each specialist to be trained and updated independently?

Multi-agent systems offer a natural way for specialists to collaborate \citep{du2023debate}. Communicating in natural language, however, requires each sender to generate tokens autoregressively and each recipient to process them. Recent work on latent communication explores a more direct alternative in which agents exchange internal representations \citep{ramesh2025communicating,zou2025latentmas}. In looped Transformers, a shared stack of layers repeatedly processes its own output \citep{zhu2025ouro}. \emph{Thinking is Talking} \citep{chen2026thinking} shows that this recurrent boundary doubles as a communication interface. One model instance can pass its hidden states to another, which continues the computation without additional communication training or intermediate text generation.

The original experiments on native latent communication (NLC) primarily connected instances with identical weights. These instances could see different contexts but shared the same parametric knowledge. Independent fine-tuning changes both what each specialist knows and how it processes an incoming state. \emph{Can specialists still communicate after training independently? Can they retain their respective strengths across tasks? Can they use knowledge learned separately to solve a single problem together?}

We find that specialists independently fine-tuned from the same Ouro checkpoint retain a highly compatible interface for exchanging contextual evidence. By passing intermediate states between them, we can allocate a fixed number of recurrent steps across specialists and preserve their strengths on different tasks (Figure~\ref{fig:overview}). Combining facts within a single problem poses a further challenge. A sender can retrieve a fact from its weights and decode it reliably from a hidden state that fails to trigger a second lookup in the receiver. Building on DiscoLoop \citep{fu2026discoloop}, we convert the sender's prediction into an input embedding that the receiver can use to retrieve a fact of its own (Figure~\ref{fig:reply}).

These results suggest that a system could acquire new capabilities by adding independently trained specialists while leaving existing models unchanged. Whether such gains persist as the number of specialists grows remains open.

\paragraph{Contributions.}
\begin{itemize}
  \item \textbf{Communication compatibility.} We show that independently fine-tuned specialists retain a shared native communication interface despite substantial representational drift. Compatibility remains high after reasoning post-training, varies across model sizes, and drops sharply across pretraining lineages.
  \item \textbf{Capability aggregation.} Across four benchmarks, two fixed NLC schedules beat the highest-scoring of 12 matched-budget output ensembles by 6.88 and 6.04 percentage points, respectively. Both approach full-depth ensemble accuracy at roughly half the estimated inference FLOPs.
  \item \textbf{Knowledge composition.} We uncover a gap between what one specialist can decode from its weights and what another can use in subsequent computation. Training-free, vocabulary-based \emph{knowledge materialization} bridges this gap, raising two-hop accuracy from 0.39\% to 46.39\% in free generation and from 24.90\% to 88.09\% with four choices. By independently swapping each expert's weights, we show that both learned mappings jointly determine the answer to a fixed question.
\end{itemize}

\section{Related work}
\label{sec:related}

\paragraph{Latent communication and representation alignment.}
Language model agents can communicate by exchanging internal activations \citep{ramesh2025communicating}. LatentMAS shares latent reasoning trajectories through a working memory \citep{zou2025latentmas}. StateBridge uses a closed-form orthogonal map to align the sender's final hidden states with the receiver's input space \citep{peng2026statebridge}. TransLatent maps independently pretrained models into a common coordinate system, enabling a receiver to continue computation from translated or pooled states and to recover facts from another model \citep{greenhalgh2026translatent}. \emph{Thinking is Talking} shows that instances of the same looped Transformer can exchange states directly at recurrent boundaries without explicit alignment \citep{chen2026thinking}. We ask whether this native interface survives independent specialization and allows models to draw on complementary skills.

\paragraph{Capability aggregation across specialized models.}
Ensembles combine predictions from independently trained models \citep{lakshminarayanan2017deep}, while model merging combines fine-tuned weights or task vectors in parameter space \citep{wortsman2022soups,ilharco2023editing}. Sparse mixture-of-experts models increase capacity by routing inputs to a subset of experts, typically trained jointly with the router \citep{shazeer2017outrageously}. We keep independently trained specialists intact and divide a fixed budget of recurrent steps among them. This lets us compare exchanging intermediate states with combining final predictions at the same computational cost.

\paragraph{Parametric knowledge composition.}
Language models can answer each component of a multi-hop question correctly yet fail on the full question \citep{press2023compositionality,chandradevan2026depth}. DiscoLoop identifies one source of this gap within a single looped model. A hidden state can encode a readily decodable intermediate entity while remaining poorly aligned with its input embedding. DiscoLoop addresses this mismatch by passing embeddings alongside hidden states across iterations \citep{fu2026discoloop}. We study the same mismatch across independently trained experts, each of which learns only one hop. By varying the facts learned by either expert while holding the question fixed, we test whether the answer tracks both experts' knowledge.

\section{Cognitive composability}
\label{sec:formulation}

We use \emph{cognitive composability} to describe the ability to combine independently learned capabilities at inference time without joint training.

\subsection{Problem formulation}

We independently fine-tune $N$ specialists from a common checkpoint $\mathcal M_0$. Each $\mathcal M_i$ has weights $\theta_i=\theta_0+\Delta\theta_i$, with $\Delta\theta_i$ learned on $\mathcal D_i$ without access to other specialists' updates. A communication protocol $\mathcal C$ coordinates the frozen specialists at inference time:
\begin{equation}
  \hat y=\mathcal F_{\mathcal C}(x;\theta_1,\ldots,\theta_N).
  \label{eq:system}
\end{equation}
We isolate each specialist's contribution by replacing its weights while holding the input and other specialists fixed. We also test compatibility across sizes and pretraining lineages.

\subsection{Native latent communication}

Each recurrent step applies the same stack of layers to specialist $i$'s hidden states \citep{zhu2025ouro}:
\begin{equation}
  H_i^{(r+1)}=F_{\theta_i}(H_i^{(r)}),\qquad H_i^{(r)}\in\mathbb R^{n_i\times d},
  \label{eq:recurrent}
\end{equation}
where $n_i$ is the sequence length and $d$ is the hidden width.

In native latent communication (NLC), introduced by \emph{Thinking is Talking} \citep{chen2026thinking}, models exchange hidden states without additional training, coordinate alignment, or intermediate text generation. After $s$ sender steps and $r$ receiver steps,
\begin{equation}
  H_B^{(r)}[\mathcal J]\leftarrow H_A^{(s)}[\mathcal I],
  \label{eq:handoff}
\end{equation}
where $\mathcal I$ and $\mathcal J$ index equal numbers of sender and receiver positions. The receiver retains its other states and resumes computation with its own weights. When both models process the same input, the handoff can span the entire sequence.

\begin{figure*}[!t]
\centering
\includegraphics[width=0.85\linewidth]{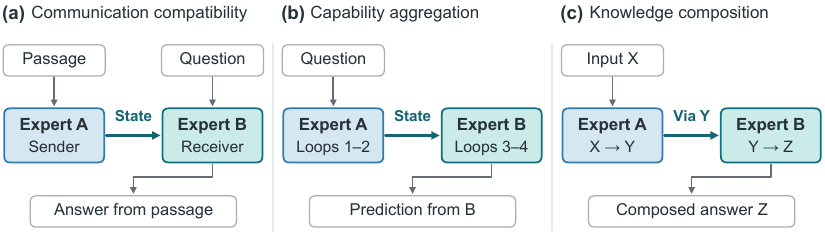}
\caption{\textbf{Three tests of cognitive composability.} We separate contextual evidence from the question in (a), divide a fixed computation budget between specialists in (b), and assign each of two required facts to a different specialist in (c).}
\label{fig:framework}
\end{figure*}

\subsection{Three levels of cognitive composability}

Figure~\ref{fig:framework} distinguishes three levels by what a correct answer requires of each model.

\paragraph{Communication compatibility.}
Sender $A$ reads passage $c$ and sends $m_A(c)$ to receiver $B$, which answers question $q$. We measure accuracy gain over shuffled messages and normalize it by $B$'s self-communication gain:
\begin{equation}
  G_{A\to B}=\operatorname{Acc}_B(m_A)-\operatorname{Acc}_B(\widetilde m_A),
  \; R_{A\to B}=\frac{G_{A\to B}}{G_{B\to B}}.
  \label{eq:compatibility}
\end{equation}
We report $G$ in percentage points (pp) and $R$ as a percentage. When the reference gain is clearly positive, retention near 100\% indicates that switching senders preserves the benefit of communication. We also compare against omitting the message, since a mismatched passage can itself hurt accuracy.

\paragraph{Capability aggregation.}
Let $a_k(\mathcal M)$ denote accuracy on task $k$, and $A_{\mathcal C}$ and $A_0$ the mean accuracies of the system and base model across $K$ tasks. We measure aggregation efficiency (AE) relative to the best specialist on each task:
\begin{equation}
  A_{\mathrm{ref}}=\frac{1}{K}\sum_{k=1}^K\max_i a_k(\mathcal M_i),
  \qquad \mathrm{AE}=\frac{A_{\mathcal C}-A_0}{A_{\mathrm{ref}}-A_0}.
  \label{eq:aggregation}
\end{equation}
For $A_{\mathrm{ref}}>A_0$, $\mathrm{AE}=1$ indicates equal mean gains. Gains on one task can offset losses on another, and AE can exceed one. We compare NLC with independent predictions combined under the same total recurrent budget.

\paragraph{Knowledge composition.}
We assign the mapping $f_A:x\mapsto y$ exclusively to $A$ and $g_B:y\mapsto z$ exclusively to $B$. The system must compute
\begin{equation}
  \mathcal F_{\mathcal C}(x;\theta_A,\theta_B)=g_B(f_A(x)).
  \label{eq:composition}
\end{equation}
To test dependence on both mappings, we hold $x$ fixed and independently vary the first-hop specialist $A_i$ and the second-hop specialist $B_j$, with $i,j\in\{0,1\}$. Write $\hat z_{ij}(x)$ for the prediction under each pairing. We choose mappings that yield four distinct destinations for each input and define counterfactual joint success as
\begin{equation}
  J=\mathbb E_x\!\left[\prod_{i,j\in\{0,1\}}
  \mathbf 1\!\left\{\hat z_{ij}(x)=g_j(f_i(x))\right\}\right].
  \label{eq:counterfactual}
\end{equation}
An input counts as a success only if all four predictions track the corresponding changes in expert knowledge.

A compatible interface need not preserve specialist performance across tasks. Even a system that retains every specialist's strengths may fail when a single answer requires knowledge from both.

\section{Native communication after specialization}
\label{sec:compatibility}

\subsection{Communication after independent specialization}

We independently fine-tune all parameters of Ouro-1.4B \citep{zhu2025ouro} on QASC \citep{khot2020qasc} and LogiQA~2.0 \citep{liu2023logiqa} to obtain science and logic specialists. We test passage transfer in both directions on 256 questions from a third task, RACE \citep{lai2017race}.

Fine-tuning can change the receiver's own reading ability. We therefore hold the receiver fixed and replace only the sender. We test whether the resulting loss in message gain relative to self-communication falls below a non-inferiority margin of 5 percentage points (pp).

\begin{table}[tbp]
\centering\small
\caption{\textbf{Communication between independently fine-tuned specialists.} Entries show RACE message gain (pp) / retention (\%) relative to the same receiver paired with itself. Columns give training tokens per specialist. Dashes indicate untested pairs.}
\label{tab:pairs}
\setlength{\tabcolsep}{2.7pt}
\resizebox{\linewidth}{!}{%
\begin{tabular}{@{}lrrr@{}}
\toprule
Sender $\rightarrow$ receiver & 100K & 500K & 1M\\
\midrule
Science $\rightarrow$ logic & 37.50 / 97.96 & 40.63 / 96.30 & 39.06 / 103.09\\
Logic $\rightarrow$ science & 36.72 / 101.08 & 40.63 / 99.05 & 42.58 / 104.81\\
Science $\rightarrow$ mathematics & 37.11 / 102.15 & --- & ---\\
Mathematics $\rightarrow$ science & 37.11 / 102.15 & --- & ---\\
\bottomrule
\end{tabular}}
\end{table}

Science and logic specialists meet the 5 pp margin in both directions at all three training budgets (Table~\ref{tab:pairs}). Across these six comparisons, the largest simultaneous one-sided 95\% upper bound on gain loss is 4.69 pp (Appendix~\ref{ap:fine}). Compatibility also extends to generative supervision. Pairing the science specialist with a model trained on full NuminaMath-1.5 solutions preserves 102.15\% of the reference gain in both directions (Appendix~\ref{ap:training}).

\begin{figure}[!htbp]
\centering
\includegraphics[width=\linewidth]{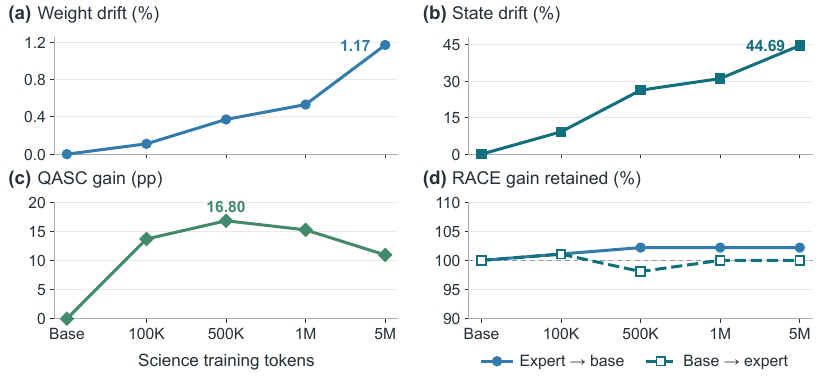}
\caption{\textbf{Representation drift and functional compatibility.} As science training progresses, (a) weight drift and (b) first-loop state drift continue to grow after (c) the QASC gain peaks. (d) RACE message gain stays close to the same-receiver reference in both directions. Checkpoints are equally spaced for clarity.}
\label{fig:drift}
\end{figure}

We extend science training to 5M tokens and measure parameter drift and first-loop state drift on matched inputs:
\begin{equation}
 D_\theta=\frac{\|\theta_i-\theta_0\|_2}{\|\theta_0\|_2},
 \qquad D_H=\frac{\|H_i^{(1)}-H_0^{(1)}\|_F}{\|H_0^{(1)}\|_F}.
 \label{eq:drift}
\end{equation}
From 100K to 5M tokens, weight drift rises from 0.11\% to 1.17\% and state drift from 9.20\% to 44.69\%. The QASC gain peaks at 500K tokens, while communication retention remains close to 100\% throughout (Figure~\ref{fig:drift}).

At 5M tokens, switching the sender between the base and science models changes RACE accuracy by less than 1 pp for either receiver. The logic specialist shows 46.88\% state drift at 1M tokens, yet both science--logic directions retain over 100\% of the reference gain. \textbf{Substantial representation drift can coexist with a stable communication interface.}

\begin{figure*}[!t]
\centering
\includegraphics[width=0.85\linewidth]{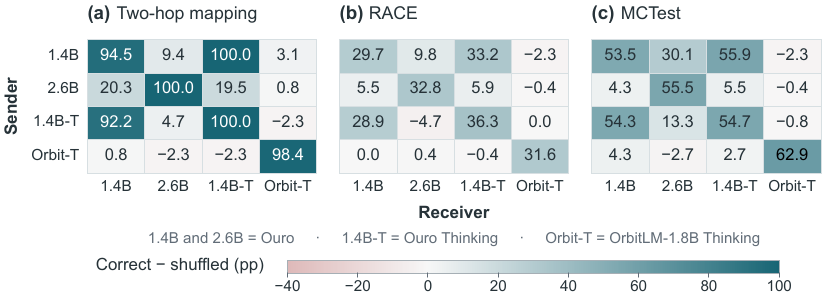}
\caption{\textbf{Transmitting contextual evidence at the first loop boundary.} Each cell gives accuracy with the correct message minus accuracy with a shuffled message, in percentage points. 1.4B and 2.6B denote the Ouro base models. 1.4B-T and Orbit-T denote Ouro-1.4B-Thinking and OrbitLM-1.8B-Thinking. Rows send, columns receive. The Mapping task supplies facts in context.}
\label{fig:gain}
\end{figure*}

\subsection{Communication across model lineages}

We compare Ouro-1.4B, its reasoning-tuned Thinking variant, and Ouro-2.6B \citep{zhu2025ouro} with OrbitLM-1.8B-Thinking \citep{orbitlm}. OrbitLM was pretrained independently but shares Ouro-1.4B's hidden width and 24-layer recurrent stack design.

We evaluate all 16 ordered pairs on RACE and MCTest \citep{richardson2013mctest} (256 questions each) and a two-hop mapping task (128 questions). In all three tasks, the sender receives the evidence in context. In the 48 primary comparisons, both models complete one step before transmission, and the receiver then runs three more steps. We count communication as effective only when correct messages outperform both shuffled and absent messages after Holm correction across the 36 cross-checkpoint comparisons for each control \citep{holm1979simple} (Appendix~\ref{ap:main}).

\paragraph{Across post-training stages.}
All six comparisons between Ouro-1.4B and its Thinking variant pass the effectiveness test (Figure~\ref{fig:gain}). Each retains over 91\% of the reference gain, and four also meet the 5 pp non-inferiority margin.

\paragraph{Across sizes.}
Only three of twelve comparisons between Ouro sizes pass. Gains depend on direction and task. From Ouro-1.4B to Ouro-2.6B, correct messages outperform shuffled ones by 30.08 pp on MCTest. On RACE, they outperform shuffled messages by 9.77 pp yet reduce accuracy by 11.33 pp relative to omitting the message.

\paragraph{Across pretraining families.}
None of the 18 comparisons between Ouro and OrbitLM pass, despite strong self-communication in both families. Shared hidden width and a similar recurrent architecture alone do not guarantee compatibility.

\subsection{Computational depth and representation alignment}

Models may require different amounts of computation to produce mutually usable states. We explore all combinations of four sender depths and three receiver depths, yielding 576 configurations across model pairs and tasks.

\begin{figure*}[!t]
\centering
\includegraphics[width=0.885\linewidth]{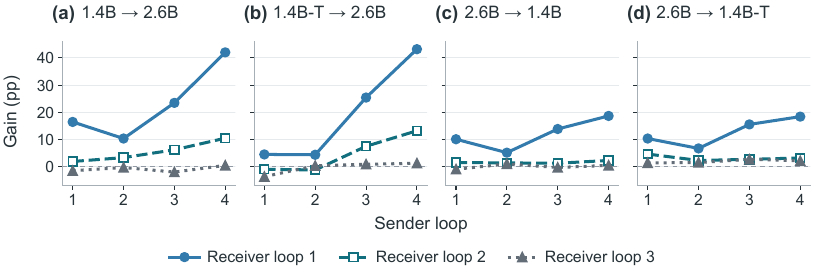}
\caption{\textbf{Sensitivity to sender depth across Ouro sizes.} Each curve fixes the receiver's injection step and averages message gain equally across the three tasks. In all four directions, the highest mean occurs when the sender finishes step four and the receiver has completed step one. Earlier receipt also leaves more steps for subsequent computation.}
\label{fig:depthcurve}
\end{figure*}

Sending later can substantially improve cross-size communication (Figure~\ref{fig:depthcurve}). With Ouro-2.6B receiving at its first boundary, moving the Ouro-1.4B-Thinking sender from step one to four raises message gain on Mapping from 4.69 to 71.09 pp. Gains also increase on MCTest and RACE.

Ouro-1.4B applies 24 layers per step and Ouro-2.6B applies 48. For the two smaller senders paired with the larger receiver, a contrast balancing sender and receiver depths favors \emph{mismatched} cumulative layer counts by 12.27 pp (95\% CI $[9.21,15.33]$, Appendix~\ref{ap:depth}). In contrast, all 216 gains between Ouro and OrbitLM lie between $-5.47$ and $5.47$ pp. Varying depth alone fails to restore reliable cross-family communication.

Across the 18 cross-family comparisons, matching state RMS yields a mean gain of $-0.07$ pp. An orthogonal Procrustes map fitted on separate unlabeled text \citep{schonemann1966generalized} raises it to 5.82 pp. On Mapping, alignment raises the gain from OrbitLM to Ouro-1.4B from 0.78 to 22.66 pp, well below the 94.53 pp self-reference (Appendix~\ref{ap:main}).

\textbf{Native communication is robust to specialization but sensitive to model lineage.} Differences in training data, tokenization, and architecture preclude isolating the causal role of shared ancestry.

\section{Capability aggregation under a fixed compute budget}
\label{sec:aggregation}

If independently trained specialists can continue each other's computations, can they retain their respective strengths within the inference budget of a single model?

A looped Transformer lets us allocate recurrent steps across specialists. For a budget of $T$ steps, let $\pi_t$ identify the specialist that executes step $t$. The specialists share a single trajectory:
\begin{equation}
 \begin{gathered}
 H^{(0)}=\operatorname{Embed}_{\pi_1}(x),\quad
 H^{(t)}=F_{\theta_{\pi_t}}(H^{(t-1)}),\\
 \hat y=\operatorname{Readout}_{\pi_T}(H^{(T)}).
 \end{gathered}
 \label{eq:schedule}
\end{equation}
Whenever the specialist changes, NLC hands off the entire sequence of states. The system embeds the input once and reads out the answer once. We fix the schedule across questions, so execution requires no task router, joint training, or additional communication module.

\begin{figure}[!htbp]
\centering
\includegraphics[width=.96\linewidth]{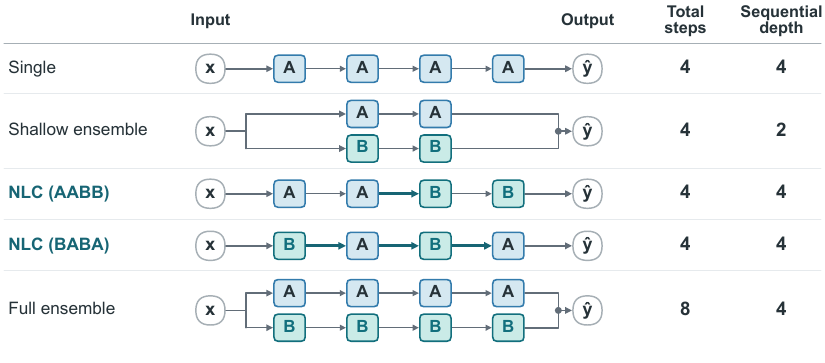}
\caption{\textbf{Allocating recurrent steps across specialists.} Each box denotes one application of a specialist's recurrent stack. AABB and BABA preserve a four-step trajectory with one and three handoffs, respectively. A $2+2$ ensemble spends the same four steps on two independent branches of depth two.}
\label{fig:schedule}
\end{figure}

\subsection{Aggregating independently acquired capabilities}

We independently fine-tune all parameters of two copies of Ouro-1.4B \citep{zhu2025ouro} on QASC \citep{khot2020qasc} and CaseHOLD \citep{zheng2021casehold}, then freeze both specialists. The schedule selected on development data, AABB, assigns the first two steps to the science specialist and the last two to the law specialist (Figure~\ref{fig:schedule}). We use this order for both domains.

\begin{table}[htbp]
\centering\small
\caption{\textbf{Two specialists, two domains.} Accuracy (\%) on 120 held-out questions per domain. Each model or schedule uses four steps per question. The oracle takes the better specialist's score separately for each domain.}
\label{tab:two_domains}
\setlength{\tabcolsep}{2.7pt}
\begin{tabular*}{\linewidth}{@{\extracolsep{\fill}}lrrr@{}}
\toprule
Model & QASC & CaseHOLD & Mean\\
\midrule
Ouro-1.4B base & 70.83 & 36.67 & 53.75\\
Science specialist & 79.17 & 58.33 & 68.75\\
Law specialist & 74.17 & \textbf{73.33} & 73.75\\
\textbf{NLC (AABB)} & \textbf{80.83} & 71.67 & \textbf{76.25}\\
\midrule
Per-domain oracle & 79.17 & 73.33 & 76.25\\
\bottomrule
\end{tabular*}
\end{table}

Each specialist leads in its own domain (Table~\ref{tab:two_domains}). NLC answers two more science questions correctly than the science specialist and two fewer law questions than the law specialist. These differences cancel, giving NLC and the per-domain oracle the same mean accuracy of 76.25\%. Relative to the base model's 53.75\%, aggregation efficiency (Eq.~\ref{eq:aggregation}) is 100\% (95\% CI $[83.33,119.45]$\%).

\subsection{Scaling to multiple domains}

We add MedQA \citep{jin2021medqa} and LogiQA~2.0 \citep{liu2023logiqa}. Across training configurations, we hold the 3,110 examples (407,854 tokens) and their exposure counts fixed. A centralized model learns all four domains. With two specialists, $A$ learns science and law, and $B$ learns medicine and logic. With four, each learns one domain. The development-selected schedules are BABA for two specialists and ABCD for four, in the order science, law, medicine, and logic.

We compare NLC with output ensembles \citep{lakshminarayanan2017deep} of the same two specialists. Starting from an even $2+2$ split, we also test $1+3$ and $3+1$. Each split combines two averaging rules (logits or probabilities) with two readouts (specialist heads or a shared head). We repeat the four readouts at $4+4$, doubling the budget.

\begin{table}[htbp]
\centering\small
\caption{\textbf{Four domains with matched training data.} Mean accuracy over 120 questions per domain. TFLOPs are estimated per question. Best denotes the highest observed accuracy among the output ensembles tested at each budget. Training FLOPs and total parameters vary.}
\label{tab:four_domains}
\setlength{\tabcolsep}{2.7pt}
\resizebox{\linewidth}{!}{%
\begin{tabular}{@{}lrrr@{}}
\toprule
System & Total steps & TFLOPs & Accuracy (\%)\\
\midrule
Centralized 1.4B & 4 & 2.18 & 64.79\\
Centralized 2.6B & 2 & 2.18 & 67.29\\
Two specialists, best ensemble & 4 & 2.18 & 61.04\\
\textbf{Two specialists, NLC (BABA)} & 4 & 2.18 & \textbf{67.08}\\
Four specialists, NLC (ABCD) & 4 & 2.18 & 65.00\\
\midrule
Two specialists, best ensemble & 8 & 4.35 & 66.46\\
Centralized 2.6B & 4 & 4.35 & 73.13\\
\bottomrule
\end{tabular}}
\end{table}

\paragraph{Output ensembles.}
On the same 480 evaluation questions, BABA scores 67.08\%, compared with 57.29\% for probability averaging at $2+2$. It beats even the highest score observed across all 12 four-step ensembles by \textbf{6.04 pp} (95\% CI $[2.29,9.79]$). Giving each specialist four steps closes the gap to 0.63 pp ($[-2.50,3.54]$). With specialists trained only on science and law, AABB exceeds the four-step maximum by 6.88 pp (Appendix~\ref{ap:budget}).

\paragraph{Centralized training.}
In the original four-domain evaluation, two specialists score 67.08\%, compared with 64.79\% for centralized Ouro-1.4B and 67.29\% for centralized Ouro-2.6B at two steps (Table~\ref{tab:four_domains}). The latter gap is one question out of 480 (95\% CI $[-4.38,3.96]$ pp). At four steps, centralized Ouro-2.6B leads with 73.13\%. Dividing the same four steps among four specialists yields 65.00\%. This change gives each specialist less depth and also changes the training partition and final readout.

\paragraph{Computation and communication.}
On one A6000, BABA takes 73.49 ms per question, close to the $2+2$ ensemble's 73.15--73.42 ms and about half the $4+4$ ensemble's 146--147 ms. BABA transmits 2.55 MiB of states per question across three handoffs. The ensemble exchanges 42 bytes of candidate scores and can run its branches in parallel. These timings exclude network transfers. Matching total compute leaves a difference in sequential depth that may contribute to the accuracy gap.

\subsection{Where does the gain come from?}

We group questions by whether both, one, or neither of the two dual-domain specialists answer correctly when each runs independently for four steps. Table~\ref{tab:retention} compares NLC with a $2+2$ probability ensemble within each group.

\begin{table}[htbp]
\centering\small
\caption{\textbf{Which predictions change?} Each column reports a percentage within one group. We measure errors when both specialists were correct, retained successes when exactly one was correct, and recoveries when both were wrong.}
\label{tab:retention}
\setlength{\tabcolsep}{2.7pt}
\resizebox{\linewidth}{!}{%
\begin{tabular}{@{}lrrr@{}}
\toprule
 & Both correct & One correct & Both wrong\\
Method & Error $\downarrow$ & Retention $\uparrow$ & Recovery $\uparrow$\\
\midrule
Probability ensemble ($2+2$) & 13.97 & 45.99 & \textbf{13.16}\\
\textbf{NLC (BABA)} & \textbf{3.49} & \textbf{64.23} & 11.40\\
\bottomrule
\end{tabular}}
\end{table}

NLC cuts the error rate on questions both specialists solve from 13.97\% to 3.49\%. When only one succeeds, NLC retains 64.23\% of those successes, up from 45.99\%. It recovers slightly fewer questions that both specialists miss. \textbf{The advantage over the shallow probability ensemble comes from preserving existing strengths, including successes unique to either specialist.}

A system could retain these strengths even if each question required only one specialist. Can it also solve a single problem that requires knowledge acquired separately by both?

\section{The limits of native knowledge transfer}
\label{sec:limits}

To control what each expert knows, we construct synthetic worlds with random mappings between entities. Starting from a common checkpoint, we train two experts independently on disjoint sets of 256 atomic facts each,
\[
 \mathcal K_A=\{x_i\mapsto y_i\},\qquad
 \mathcal K_B=\{y_i\mapsto z_i\}.
\]
Single-hop questions test access to either set of facts. Two-hop questions require the system to infer $z$ from $x$ through $y$. We use these worlds for diagnosis and reserve two new worlds for the counterfactual evaluation in Section~\ref{sec:composition}.

\subsection{Aggregation does not imply composition}

We first let both experts process the same question independently and average their final states. Immediately before a shared linear output head $W$, this operation is equivalent to averaging logits:
\begin{equation}
 W\!\left(\tfrac12(h_A+h_B)\right)=\tfrac12(Wh_A+Wh_B).
 \label{eq:ensemble}
\end{equation}

\begin{figure}[!htbp]
\centering
\includegraphics[width=.94\linewidth]{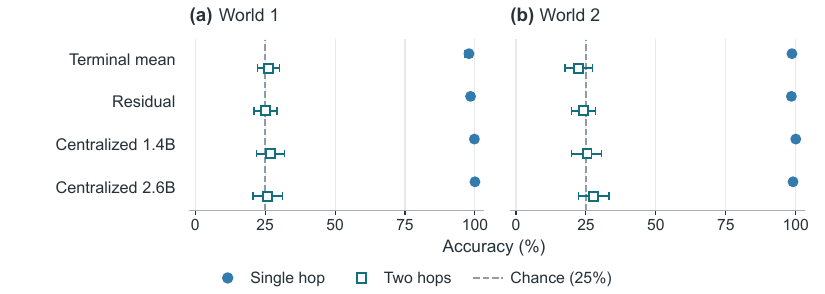}
\caption{\textbf{Single-hop retrieval and two-hop composition.} Each world contains 512 single-hop and 256 two-hop questions with four choices. Both terminal pooling and centralized training yield near-perfect retrieval of individual facts, yet direct two-hop accuracy remains near chance (25\%).}
\label{fig:split}
\end{figure}

Terminal averaging retrieves 97.85\% and 98.63\% of individual facts in the two worlds, yet answers only 26.17\% and 22.27\% of two-hop questions correctly (Figure~\ref{fig:split}). Even centralized Ouro-1.4B and Ouro-2.6B models \citep{zhu2025ouro} trained on both sets of facts score near chance on direct two-hop questions despite exceeding 99\% on single-hop retrieval. The difficulty thus extends beyond communication between models, consistent with earlier findings on multi-hop reasoning \citep{press2023compositionality,chandradevan2026depth}.

Terminal pooling leaves neither expert a chance to use the other's result in a subsequent lookup.

\subsection{The last-specialist effect}

We isolate the effect of a handoff on single-hop retrieval by alternating experts in the order ABAB. At every recurrent boundary, we apply the same base-model output head to the same prediction positions.

\begin{figure}[!htbp]
\centering
\includegraphics[width=.94\linewidth]{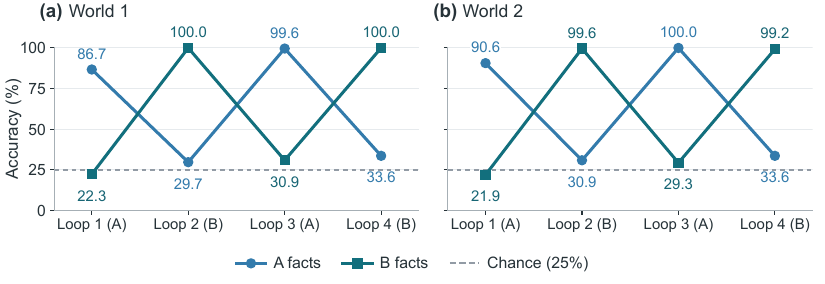}
\caption{\textbf{The last-specialist effect.} Each curve tracks accuracy on one expert's facts as the two experts alternate recurrent steps. The questions and readout remain fixed. Accuracy rises whenever the expert that learned the fact takes over.}
\label{fig:last}
\end{figure}

In the first world, accuracy on $A$'s facts falls from 86.72\% to 29.69\% when $B$ takes over and rebounds to 99.61\% when $A$ resumes. Both worlds show this \emph{last-specialist effect} (Figure~\ref{fig:last}). Swapping the output head or final normalization among the specialists and the base changes accuracy by at most 2.34 pp, locating the larger shifts within the recurrent computation.

\paragraph{What survives a handoff?}
At fixed input, we replace the sender with one trained on a different mapping. After one receiver step, the resulting state difference retains 44.60\% of its norm for $A\to B$ and 88.50\% for $B\to A$, but its cosine similarity to the original difference is only 0.142 and 0.185, respectively. The gain on the alternative target drops from 96.88 and 95.31 pp to 4.69 pp in both directions.

Across four schedules, exploratory low-rank protection raises immediate accuracy on the preceding expert's facts from 31.51\% to 72.92\%. Two unprotected steps later, accuracy falls to 25.91\% (Appendix~\ref{ap:protection}).

\subsection{Contextual vs.\ parametric knowledge}

In Section~\ref{sec:compatibility}, the sender read the evidence in context. Here it must retrieve a fact from its weights.

For the same two-hop task, we independently vary whether each relation appears in context (C) or must be retrieved from parameters (P). The first letter denotes the sender's source and the second the receiver's. Across 512 questions in two worlds, the receiver accepts a native message after its first step and runs three more.

\begin{table}[htbp]
\centering\small
\caption{\textbf{Knowledge source and native communication.} We select sender depth on development questions for each condition. Gain compares correct and shuffled messages in percentage points.}
\label{tab:source}
\setlength{\tabcolsep}{2.7pt}
\resizebox{\linewidth}{!}{%
\begin{tabular}{@{}llrrr@{}}
\toprule
Sender & Receiver & Accuracy (\%) & Gain (pp) & 95\% CI (pp)\\
\midrule
Context & Context & 31.84 & $+7.03$ & $[3.91,10.16]$\\
Parameters & Context & 25.59 & $+0.20$ & $[-1.76,2.15]$\\
Context & Parameters & \textbf{45.70} & $\mathbf{+19.92}$ & $[15.23,24.22]$\\
Parameters & Parameters & 26.56 & $-0.98$ & $[-4.69,2.54]$\\
\bottomrule
\end{tabular}}
\end{table}

\begin{figure}[!htbp]
\centering
\includegraphics[width=\linewidth]{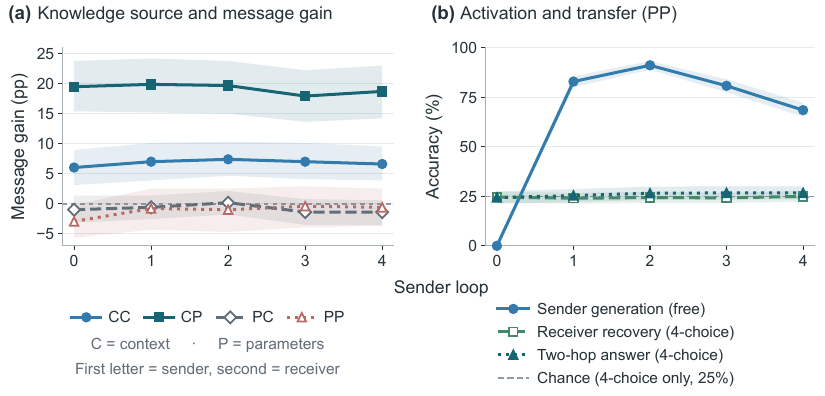}
\caption{\textbf{Knowledge activation and transfer.} (a) Message gain by knowledge source and sender depth. Step zero transmits embeddings. (b) In PP, the sender freely generates both tokens of $y$. The receiver identifies $y$ or $z$ among four choices, so the 25\% chance level applies only to the receiver.}
\label{fig:activation}
\end{figure}

The largest gain, 19.92 pp, occurs when the sender reads $y$ and the receiver retrieves $z$ from its weights (CP). Even sending the input embeddings before any recurrent step yields a 19.53 pp gain. When the sender must instead retrieve $y$ from its parameters (PP), the gain falls to near zero. The same pattern holds with contextual evidence at the receiver (CC vs.\ PC) and at matched sender depths (Figure~\ref{fig:activation}a).

\paragraph{Has the sender retrieved the knowledge?}
We vary sender depth from zero to four steps and test whether the sender retrieves $y$, the receiver recovers $y$, and the receiver uses it to find $z$.

At two steps, the sender identifies $y$ among four choices with 99.41\% accuracy and freely generates both tokens correctly on 467 of 512 questions (91.21\%). Even on those 467 questions, the receiver recovers $y$ only 24.84\% of the time. Across all five depths, PP accuracy on $z$ ranges from 24.41\% to 26.76\% (Figure~\ref{fig:activation}b).

\paragraph{Decodability does not imply usability.}
DiscoLoop observes a gap between decoding and reuse across iterations of one model \citep{fu2026discoloop}. Here the gap arises across independently trained specialists when the sender retrieves the entity from its weights.

Free generation also gives the sender an additional forward pass conditioned on its first token. In a separate 512-example probe at depth two, the native readout predicts the first token correctly 97.85\% of the time but recovers no complete pairs in one pass. A second pass raises full-entity accuracy to 97.27\%. This probe measures what the readout can recover and leaves open how much information about the second token the first state contains (Appendix~\ref{ap:probe}).

\textbf{Predicting an entity and encoding it for subsequent computation are functionally distinct.} Can we turn a retrieved prediction into an input that another expert can use?

\section{Knowledge materialization and composition}
\label{sec:composition}

\subsection{On-demand knowledge materialization}

\paragraph{Native knowledge query.}
Specialist $B$ knows $y\mapsto z$ but lacks $y$. It processes the original question $q$ for one step, then passes its state to $A$ through the native interface of \citet{chen2026thinking}:
\begin{equation}
 H_B^{(1)}=F_{\theta_B}(H_B^{(0)}),\qquad
 H_{A\gets B}=F_{\theta_A}(H_B^{(1)}).
 \label{eq:nativequery}
\end{equation}
We fix the partner and query time. The request depends on the question and requires no generated text.

In a single-hop diagnostic on 256 questions across two worlds, $A$ retrieves its own facts with 100\% accuracy from $B$'s request. For a \emph{native return}, we average the returned states at two prediction positions with $B$'s corresponding second-step states. Immediate four-choice accuracy on $A$'s facts reaches 97.66\%, then falls to 27.34\% after one more step by $B$ (Appendix~\ref{ap:probe}). The immediate score can reflect output averaging.

\paragraph{Knowledge materialization (KM).}
Adapting the embedding intervention studied in DiscoLoop \citep{fu2026discoloop}, we use the existing vocabulary head and input embeddings to convert a prediction into a message. Let $\ell_t$ denote $A$'s logits for token $t$ of the intermediate entity and $E\in\mathbb R^{|\mathcal V|\times d}$ the input embedding matrix. The soft return uses the expected embedding under the full vocabulary distribution:
\begin{equation}
 p_t=\operatorname{softmax}(\ell_t),\quad e_t=E^\top p_t,\quad M_y=[e_1,\ldots,e_L].
 \label{eq:soft}
\end{equation}
For a multi-token entity, each embedding conditions the next prediction. Specialist $B$ receives $M_y$ alongside the original question.

\begin{figure*}[!t]
\centering

\includegraphics[width=.86\linewidth]{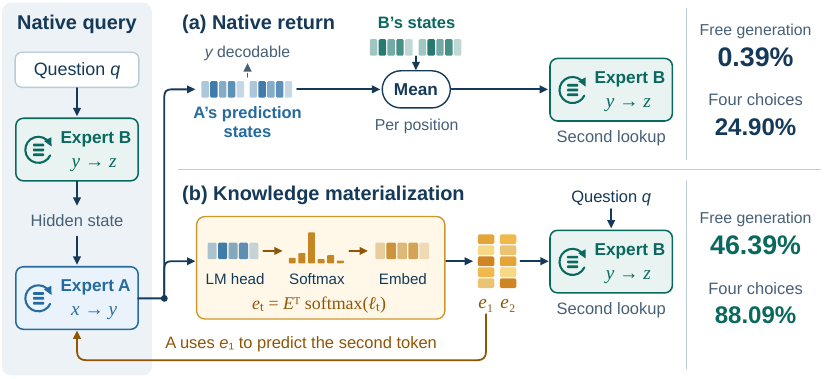}
\caption{\textbf{One native query, two return paths.} $B$ sends its first-step state to $A$. The native path returns prediction states. The materialized path returns the intermediate entity as a sequence of input embeddings for $B$'s second lookup.}
\label{fig:reply}
\end{figure*}

We call the combination of a native query and a soft, vocabulary-mediated reply \textbf{NLC + KM} (Figure~\ref{fig:reply}). It requires no additional training, learned communication module, or discrete intermediate decoding. Vocabulary projection and sequential prediction still incur computation. We also test returning the most likely token's embedding (hard return) or its ID, in which case $B$ performs the embedding lookup.

\subsection{From prediction to computation}

On 256 two-hop questions across two diagnostic worlds, we track accuracy on $z$ after each receiver step. We inject $A$'s second-step reply at fixed positions after $B$'s first step and run $B$ for three more steps.

\begin{table}[htbp]
\centering\small
\caption{\textbf{When does the receiver recover the destination?} Four-choice accuracy (\%) on $z$ immediately after injection and after each additional receiver step. The oracle supplies the true intermediate embedding at the same positions.}
\label{tab:replysteps}
\setlength{\tabcolsep}{2.7pt}
\begin{tabular*}{\linewidth}{@{\extracolsep{\fill}}lrrrr@{}}
\toprule
Return & Immediate & $+1$ step & $+2$ steps & $+3$ steps\\
\midrule
Native state & 25.00 & 24.61 & 25.00 & 26.17\\
Hard embedding & 25.00 & 48.05 & 65.63 & 59.77\\
\textbf{Soft embedding} & 25.00 & \textbf{48.44} & \textbf{66.80} & \textbf{61.72}\\
\midrule
Oracle embedding & 25.00 & 48.83 & 67.58 & 61.72\\
\bottomrule
\end{tabular*}
\end{table}

All four conditions start at chance (Table~\ref{tab:replysteps}). With a soft return, accuracy reaches 66.80\% after two steps, while the native return stays near chance. After three steps the gap is 35.55 pp (95\% CI $[30.08,41.02]$). Replacing $y$ with another valid entity increases the rate of predicting its corresponding destination by 48.83 pp. Together, these results indicate that the receiver uses the materialized entity to retrieve a fact from its own weights.

\begin{figure*}[!t]
\centering
\includegraphics[width=.76\linewidth]{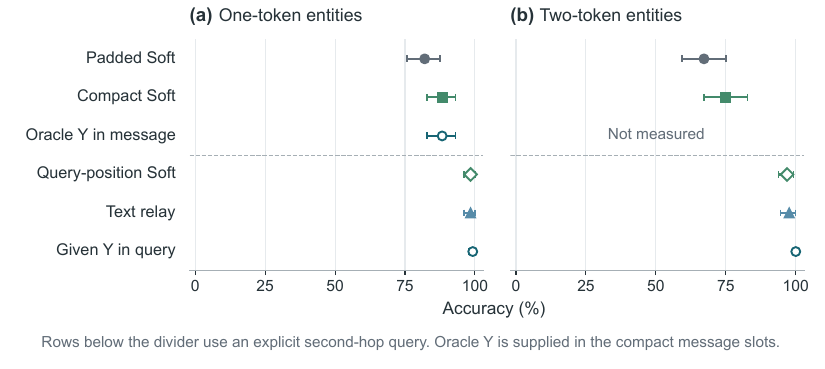}
\caption{\textbf{Where the receiver reads the intermediate entity matters.} Each panel covers 128 questions. The bottom three conditions supply an explicit second-hop query, changing both placement and task structure. Appendix~\ref{ap:material} gives the layout controls.}
\label{fig:placement}
\end{figure*}

\paragraph{Message placement.}
On 128 held-out two-token questions, soft returns yield 67.19\% accuracy in a padded layout, 75.00\% in a compact layout, and 96.88\% at the entity positions of an explicit second-hop query (Figure~\ref{fig:placement}). Text relay reaches 97.66\%. Both query-position methods reach 98.44\% in a separate single-token world.

The explicit query improves destination accuracy over padding by 29.69 pp (95\% CI $[21.88,37.50]$), even as $B$'s accuracy in reproducing $y$ falls from 73.44\% to 61.72\%. Because this query decomposes the task, our primary test gives $B$ only the original question and the reply.

\subsection{Counterfactual knowledge composition}

In each of two new random worlds, $A_0,A_1$ independently learn first-hop mappings $f_0,f_1$, and $B_0,B_1$ learn second-hop mappings $g_0,g_1$. At fixed input, swapping only the weights yields four distinct targets:
\begin{equation}
 \mathbf Z(x)=
 \begin{pmatrix}
 g_0(f_0(x)) & g_1(f_0(x))\\
 g_0(f_1(x)) & g_1(f_1(x))
 \end{pmatrix}.
 \label{eq:joint}
\end{equation}
We test 128 questions per world, yielding 256 groups and 1,024 predictions per method. In free generation, the receiver greedily predicts both tokens without candidates. In four-choice scoring, it receives the shared first token and ranks the four possible completions. Each group uses the same four targets in the same order across pairings. We report full-entity exact match (EM) and the fraction of groups solved under all four pairings ($J$, Eq.~\ref{eq:counterfactual}).

Ignoring either specialist forces a deterministic system to repeat an answer along each row or column. Since the four targets are distinct, it can solve at most two cells per group and must have $J=0$ under either protocol.

\begin{figure}[!htbp]
\centering
\includegraphics[width=.97\linewidth]{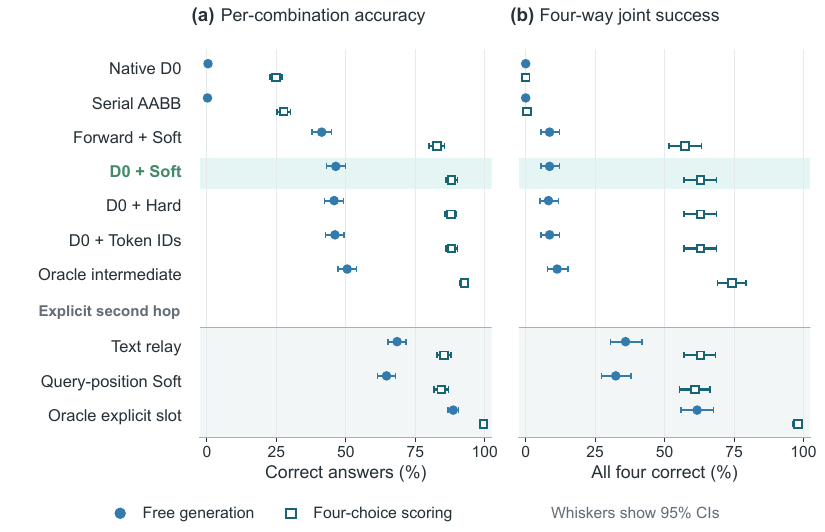}
\caption{\textbf{Dependence on both specialists.} D0 denotes the native query and D0 + Soft denotes NLC + KM. We report accuracy over 1,024 answers (left) and the fraction of 256 questions solved under all four pairings (right). The bottom three methods provide an explicit second-hop query. Appendix~\ref{ap:factorial} (Table~\ref{tab:fact}) gives the exact scores and independent baselines.}
\label{fig:factorial}
\end{figure}

\paragraph{Joint dependence.}
\textbf{With no answer choices, NLC + KM generates all four correct destinations for 22 of 256 questions} ($J=8.59\%$, 95\% CI $[5.47,12.11]$\%). For example, starting at \texttt{PM WH} and following \texttt{vexi} then \texttt{nazu} yields \texttt{DI MC}, \texttt{DI CE}, \texttt{DI LE}, and \texttt{DI RC} in the row order of Eq.~\ref{eq:joint}. Swapping either specialist changes the answer exactly as its learned mapping predicts.

Across individual predictions, free-generation EM rises from 0.39\% with a native return to 46.39\% with NLC + KM (475/1,024). Neither specialist alone, serial NLC, the logit ensemble, nor the native return solves a complete group (Figure~\ref{fig:factorial}).

\paragraph{Recognition and generation.}
With choices, NLC + KM identifies 902 of 1,024 targets (88.09\%) and solves 161 of 256 groups ($J=62.89\%$). Of the 427 answers it recognizes but fails to generate, 396 already go wrong at the first token, which the choice task supplies. Joint success exceeds the conditional permutation baseline in both settings (Appendix~\ref{ap:factorial}).

\paragraph{Does continuity matter?}
The soft return improves free-generation EM by just 0.59 pp over hard embeddings (95\% CI $[-0.49,1.66]$). Token IDs yield 46.09\% EM. We find little evidence that preserving the full distribution adds value beyond vocabulary-based conversion.

\paragraph{Where do errors remain?}
A diagnostic readout recovers the complete intermediate entity in 91.80\% of cases. On those cases, $B$ reaches 50.21\% accuracy in free generation and 92.13\% with choices. Even supplying the true intermediate in the same prefix yields only 50.49\% free-generation EM overall. Placing it in an explicit second-hop query raises EM to 88.67\%. How the receiver incorporates a fact into its current computation remains a major constraint.

\textbf{Independently acquired knowledge can jointly determine the outcome of a single inference without joint training.}

\section{Discussion and conclusion}
\label{sec:discussion}

We find that models can develop distinct capabilities through independent fine-tuning while retaining a shared interface for latent communication. Under a fixed computational budget, specialists can use this native interface to aggregate their capabilities across tasks. Combining their knowledge within a single inference poses a further challenge. A fact that one specialist can decode from its hidden state may be unusable to another. Knowledge materialization bridges this gap, allowing facts learned independently by two specialists to jointly determine the answer to the same question.

Our experiments also reveal limits to cognitive composability. Native communication varies substantially across model lineages, and reliable composition in our controlled two-hop tasks still relies on a vocabulary-mediated conversion. An open challenge is to develop interfaces that let models use one another's intermediate results directly, even as they specialize independently.

\textbf{Cognitive composability suggests a way to scale intelligence beyond the limits of any single training run.} If models retain a common interface as they learn, independent teams could develop specialists at different times and in different places, each drawing on its own data and computing resources. At inference time, these specialists could operate as a unified cognitive system whose capabilities grow with the number and diversity of the models it can bring together.

\bibliography{references}
\bibliographystyle{icml2027}

\clearpage
\appendix
\onecolumn
\setlength{\textfloatsep}{12pt plus 2pt minus 2pt}
\setlength{\intextsep}{10pt plus 2pt minus 2pt}

\section{Specialization and communication on held-out passages}
\label{ap:fine}

\paragraph{Separate the sender from the receiver.}
Let $a_{ij}^{+}$ and $a_{ij}^{-}$ denote accuracies in percent for a correct or shuffled message from $i$ to $j$. The gain, loss relative to self-communication, and retention are
\begin{equation}
 G_{ij}=a_{ij}^{+}-a_{ij}^{-}, \qquad
 L_{ij}=G_{jj}-G_{ij}, \qquad
 R_{ij}=G_{ij}/G_{jj}.
\end{equation}
We use retention only for positive reference gains. Retention above 100\% is possible. Non-inferiority places a bound on $L_{ij}$ in percentage points. A receiver whose own accuracy falls during fine-tuning can retain its interface while performing worse in absolute terms.

\paragraph{Two independently trained specialists.}
We fine-tune Ouro-1.4B separately on science and logic. For each matched training budget we measure gain loss in both directions (Table~\ref{tab:finetuned}). We jointly resample the 128 RACE passages with their paired questions 2,000 times. For a family of $m$ comparisons, the Bonferroni upper bound for each loss is the $1-0.05/m$ bootstrap quantile. The largest bound is 4.69 pp for the six science--logic comparisons and 5.08 pp when we include the six base--logic comparisons. The 5 pp criterion therefore holds jointly for the specialist pairs. At 100K tokens, both specialists score 69.14\% on held-out LogiQA, compared with 65.23\% for the base.

\begin{table}[!htbp]
\centering
\caption{\textbf{Cross-specialist passage transfer.} Correct and shuffled are RACE accuracies in percent. Gain is in pp. Retention uses the receiving specialist as both sender and receiver in the denominator. Each row uses both experts at the indicated training budget.}
\label{tab:finetuned}
\small
\begin{tabular*}{\linewidth}{@{\extracolsep{\fill}}llrrrr@{}}
\toprule
Sender $\rightarrow$ receiver & Tokens & Correct & Shuffled & Gain & Retention (\%)\\
\midrule
Science $\rightarrow$ logic & 100K & 90.23 & 52.73 & 37.50 & 97.96\\
 & 500K & 87.11 & 46.48 & 40.63 & 96.30\\
 & 1M & 86.72 & 47.66 & 39.06 & 103.09\\
\midrule
Logic $\rightarrow$ science & 100K & 89.45 & 52.73 & 36.72 & 101.08\\
 & 500K & 89.06 & 48.44 & 40.63 & 99.05\\
 & 1M & 88.67 & 46.09 & 42.58 & 104.81\\
\bottomrule
\end{tabular*}
\end{table}

\paragraph{Cohorts.}
The specialist study and the four-task evaluation use distinct question selections and evaluation layouts. For example, the base scores 71.88\% on the 256 QASC items here and 70.83\% on the 120 QASC items in Appendix~\ref{ap:budget}. We keep accuracy differences within each evaluation.

\section{What the shuffled control can miss}
\label{ap:main}
The 48 first-boundary comparisons include 12 self-communication references and 36 cross-checkpoint tests. We draw 10,000 paired bootstrap samples per task, resampling 128 RACE passages, 64 MCTest stories or 32 Mapping groups. We apply Holm correction separately across the 36 tests of each contrast. Effective communication requires positive lower endpoints of the two-sided 95\% intervals and adjusted one-sided $p<0.05$ against both shuffled and absent messages. Non-inferiority forms a third family, with a 5 pp margin relative to each receiver's self-communication gain.

\begin{figure}[!ht]
\centering
\includegraphics[width=.77\linewidth]{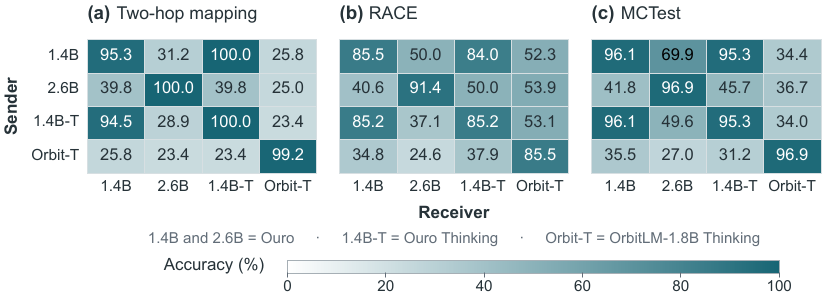}
\caption{\textbf{Accuracy with a correctly paired message.} Model labels follow Figure~\ref{fig:gain}. Each diagonal cell provides the corresponding receiver's self-communication reference.}
\label{fig:correct}
\end{figure}

\begin{figure}[!ht]
\centering
\includegraphics[width=.77\linewidth]{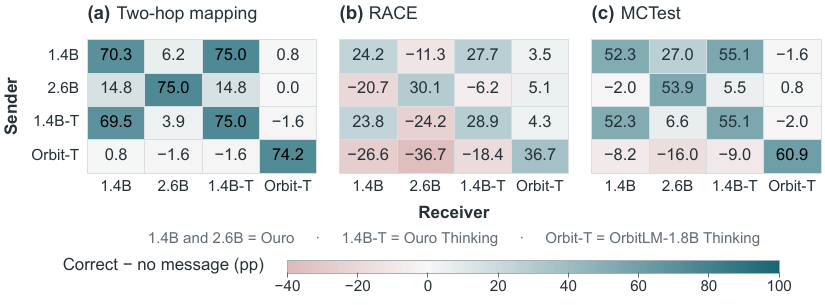}
\caption{\textbf{Change over omitting the message.} Rows send and columns receive, using the checkpoint codes above. On RACE, a message from Ouro-2.6B to Ouro-1.4B is more useful than a shuffled one by 5.47 pp, yet lowers accuracy by 20.70 pp relative to omitting it.}
\label{fig:none}
\end{figure}

\paragraph{Scale and coordinates.}
The Ouro-1.4B and OrbitLM first-loop states have mean norms of 24.85 and 38.34 in a comparison over 1,676 character-aligned spans. Their cosine similarity is 0.0033 and their linear CKA \citep{kornblith2019similarity} is 0.3349. Rescaling by root mean square gives a mean correct-minus-shuffled difference of $-0.07$ pp across the 18 cross-family comparisons. Orthogonal Procrustes alignment on separate unlabeled text improves this to $+5.82$ pp, with a $+5.56$ pp mean change over omission. OrbitLM to Ouro-1.4B on Mapping rises from $+0.78$ to $+22.66$ pp (95\% CI for the aligned gain $[13.28,32.03]$). This diagnostic introduces a fitted transform. It does not enter the native success counts.

\section{Sending depth and receiving depth}
\label{ap:depth}
We test four sending depths and three receiving depths for every ordered pair and task. This gives 576 cells and 122,880 question--cell combinations. Questions recur across cells. The grid is exploratory and the primary comparison remains fixed at $(1,1)$. Mean message gains over the grid are 45.79 pp for identical weights, 40.73 pp across post-training, 6.84 pp across sizes, and $-0.29$ pp across families.

\paragraph{Testing layer-count matching.}
For 24-layer senders and a 48-layer receiver, $(s,r)=(2,1)$ and $(4,2)$ match at 48 and 96 layers. Let $G_{sr}$ index gain by depth for a fixed direction. Comparing these cells with the other diagonal balances the two depths on each side,
\begin{equation}
 D=\tfrac12\big[(G_{21}-G_{41})+(G_{42}-G_{22})\big].
\end{equation}
The contrast is $-12.30$ pp for Ouro-1.4B to Ouro-2.6B and $-12.24$ pp for Ouro-1.4B-Thinking to Ouro-2.6B. The pooled estimate is $-12.27$ pp (95\% CI $[-15.33,-9.21]$). A layer-count rule would predict a positive contrast. The signs argue against such a rule for these directions.

\section{Task allocation, controls, and resource accounting}
\label{ap:budget}

\subsection{Training coverage and per-domain results}
\label{ap:explore}

For the four-domain comparison, two specialists split the training pool into 206,443 science and law tokens and 201,411 medicine and logic tokens. The four single-domain specialists and both centralized models cover the same 3,110 examples with matched exposure counts. The additional science--law pair below trains on only two domains. We compare methods within each pair.

\begin{table}[!htbp]
\centering
\caption{\textbf{Accuracy across four domains.} The columns contain 120 items each. The four-specialist schedule visits science, law, medicine and logic once each. This earlier evaluation supplies task breakdowns. Table~\ref{tab:budget} uses the matched-layout replay for comparisons with output ensembles.}
\label{tab:tasks}
\small
\begin{tabular*}{\linewidth}{@{\extracolsep{\fill}}lrrrrr@{}}
\toprule
Model & QASC & CaseHOLD & MedQA & LogiQA & Mean\\
\midrule
Ouro-1.4B &70.83&35.83&49.17&56.67&53.13\\
Ouro-2.6B &74.17&44.17&55.83&67.50&60.42\\
Science &79.17&57.50&52.50&70.83&65.00\\
Law &75.00&73.33&45.83&61.67&63.96\\
Medicine &72.50&50.00&51.67&63.33&59.38\\
Logic &62.50&60.83&45.83&67.50&59.17\\
\midrule
Joint 1.4B, four steps &77.50&72.50&44.17&65.00&64.79\\
Joint 2.6B, two steps &87.50&66.67&48.33&66.67&67.29\\
Joint 2.6B, four steps &90.00&73.33&52.50&76.67&73.13\\
Two dual-domain specialists, BABA &78.33&70.83&50.83&68.33&67.08\\
Four specialists &77.50&69.17&48.33&65.00&65.00\\
\bottomrule
\end{tabular*}
\end{table}

\subsection{Matched comparisons with output ensembles}

We replay all methods on the same 480 previously evaluated questions with a common batch layout. Development data determined the schedules. Pair I uses the science and law specialists from Table~\ref{tab:two_domains} on all four domains (AABB). Pair II uses the dual-domain specialists from Table~\ref{tab:four_domains} (BABA). We compare methods within each pair to hold training coverage fixed.

The fixed $2+2$ comparisons use prespecified rules. For the broader budget comparison, we take the highest observed accuracy on the evaluation set over 12 output ensembles, excluding terminal state averaging. In each of 2,000 paired bootstrap draws, we resample questions within domains, average the four domain accuracies equally and recompute the maximum. The resulting intervals describe each comparison on this evaluation set.

\begin{table}[tbp]
\centering
\caption{\textbf{Four-task accuracy at fixed total recurrent work.} Both columns use the same 480 questions. Pair I assigns science to A and law to B. Pair II assigns science and law to A, medicine and logic to B. Best denotes the highest observed score among the tested output ensembles at that budget.}
\label{tab:budget}
\small
\begin{tabular*}{\linewidth}{@{\extracolsep{\fill}}lcrr@{}}
\toprule
Method & Total steps & Pair I (\%) & Pair II (\%)\\
\midrule
Ouro-1.4B base & 4 & 53.13 & 53.13\\
Specialist A & 4 & 65.00 & 65.21\\
Specialist B & 4 & 63.96 & 58.75\\
\midrule
Logit mean, $2+2$ & 4 & 59.38 & 57.08\\
Probability mean, $2+2$ & 4 & 60.00 & 57.29\\
Terminal state mean, $2+2$ & 4 & 60.42 & 57.50\\
Best output ensemble, all splits & 4 & 61.46 & 61.04\\
\textbf{Native handoff (AABB / BABA)} & 4 & \textbf{68.33} & \textbf{67.08}\\
\midrule
Logit mean, $4+4$ & 8 & 68.33 & 66.04\\
Best output ensemble, $4+4$ & 8 & 68.54 & 66.46\\
\bottomrule
\end{tabular*}
\end{table}

\begin{table}[htbp]
\centering
\caption{\textbf{Paired gains of the native schedules over alternative uses of the budget.} Differences in pp and 95\% intervals use the 480 matched items. Values come from paired records before rounding displayed accuracies. Individual and output-ensemble comparisons are distinct.}
\label{tab:paired}
\small
\begin{tabular*}{\linewidth}{@{\extracolsep{\fill}}lrr@{}}
\toprule
Reference & Pair I, AABB & Pair II, BABA\\
\midrule
Stronger single, four steps & $+3.33\ [-0.21,5.83]$ & $+1.88\ [-1.67,5.21]$\\
Best four-step output ensemble & $+6.88\ [3.12,9.58]$ & $+6.04\ [2.29,9.79]$\\
Best eight-step output ensemble & $-0.21\ [-3.33,2.29]$ & $+0.63\ [-2.50,3.54]$\\
\bottomrule
\end{tabular*}
\end{table}

\paragraph{Reading the budget.}
For a common linear head $W$ and states immediately before projection, $W(h_A+h_B)/2=(Wh_A+Wh_B)/2$. Thus a terminal mean can implement logit averaging without exchanging logits. Applying different normalizations or expert-specific readouts can change predictions. On a single A6000, the observed times per question were 73.07 ms for AABB, 73.49 ms for BABA, 73.15--73.42 ms for $2+2$, and 146--147 ms for $4+4$. State payload counts valid token positions per handoff. Exchanging candidate scores costs 42 bytes in this setup, whereas a full vocabulary score vector costs 384 KiB. The timings exclude network transfers and do not measure multi-device speedup.

\paragraph{Prediction changes.}
For Pair I, the $2+2$ probability ensemble and AABB lose 11.69\% and 0.40\% of cases both full-depth specialists solve, retain 44.72\% and 57.72\% when exactly one succeeds, and recover 12.84\% and 9.17\% when both fail. For Pair II, see Table~\ref{tab:retention}.

The two schedules also make predictions that none of the twelve four-step output ensembles reproduce correctly. AABB solves 17 such questions and BABA solves 36. The reverse counts are nine and seven. Only two and nine of the respective successes also defeat both full-depth specialists. The evidence for a change in behavior is stronger than the evidence for a new reasoning ability.

\section{Intermediate retrieval and joint dependence}
\label{ap:probe}

\subsection{Atomic retrieval and state protection}
\label{ap:protection}

\paragraph{Changing the last specialist.}
In Figure~\ref{fig:last}, a return to high accuracy when the original expert takes over could reflect a fresh lookup from the question. To test how long a prediction remains accessible, we intervene on the state and then allow further steps without intervention.

We estimate a rank-128 subspace from calibration states and protect the corresponding components across updates. In a separate intervention, adding the projected expert increment to the base recovers 94.79\% accuracy on held-out facts. Removing it from the expert still leaves 94.27\%, down from 99.48\%. The subspace therefore supports recovery without being uniquely necessary. We treat the protection study as exploratory because the original joint necessity and sufficiency screen failed. Simple interpolation is competitive with fixed protection.

\subsection{Sender depth and joint dependence}
\paragraph{Matched sender depths.}
At steps one and two, respectively, message gains in pp are 7.03 and 7.42 for CC, $-0.59$ and 0.20 for PC, 19.92 and 19.73 for CP, and $-0.78$ and $-0.98$ for PP. Development selection yields step one for CC and CP and step two for PC and PP (Table~\ref{tab:source}).

\paragraph{Immediate readout can overstate transfer.}
In a separate single-hop experiment on 256 queries, the receiver ran a first loop and sent its state to a specialist. We averaged the specialist's return with the receiver's second-loop states at two prediction positions. Immediate four-choice accuracy on the specialist's facts reached 97.66\%. One more receiver iteration reduced accuracy to 27.34\%, compared with 26.56\% for the receiver alone at that depth. Removing candidate prefixes from the transmitted state reduced immediate accuracy to 64.06\%. These differences motivate scoring a new lookup and requiring free generation.

\begin{table}[!htbp]
\centering
\caption{\textbf{Final factorial evaluation with the soft return.} Each cell scores 256 questions. The joint row requires all four combinations to be correct for the same question. Intervals use 10,000 paired bootstrap replicates with four-cell groups kept intact.}
\label{tab:joint}
\small
\begin{tabular*}{\linewidth}{@{\extracolsep{\fill}}lrr@{}}
\toprule
Experts or metric & Free generation (\%) & Four choices (\%)\\
\midrule
$A_0, B_0$ & 41.02 & 88.28\\
$A_1, B_0$ & 39.84 & 87.11\\
$A_0, B_1$ & 56.25 & 90.23\\
$A_1, B_1$ & 48.44 & 86.72\\
\midrule
EM [95\% CI] & $46.39\ [43.07,49.80]$ & $88.09\ [86.04,90.14]$\\
Joint [95\% CI] & $8.59\ [5.47,12.11]$ & $62.89\ [57.03,68.75]$\\
\bottomrule
\end{tabular*}
\end{table}

\paragraph{Following a returned fact.}
In the factorial experiment the soft intermediate readout matches $y$ in 91.80\% of predictions. Conditional on a match, the receiver produces the correct destination in 50.21\% of free generations and 92.13\% of candidate decisions. Free generation improves by 46.00 pp over omitting the message (95\% CI $[42.68,49.41]$). We treat the intermediate readout as a diagnostic only. The soft path passes weighted embeddings onward without selecting a token ID.

\subsection{Complete counterfactual comparisons}
\label{ap:factorial}

\begin{table}[htbp]
\centering
\caption{\textbf{Two-hop retrieval from separate weights.} Exact match (EM) scores full entities. Joint success ($J$) requires four correct pairings of the same question. Each setting covers 1,024 predictions and 256 groups. The last three rows give the receiver a decomposed query. All values are percentages.}
\label{tab:fact}
\small
\begin{tabular*}{\linewidth}{@{\extracolsep{\fill}}lrrrr@{}}
\toprule
 & \multicolumn{2}{c}{Free generation} & \multicolumn{2}{c}{Four choices}\\
\cmidrule(lr){2-3}\cmidrule(l){4-5}
Condition & EM & $J$ & EM & $J$\\
\midrule
First expert alone & 0.00 & 0.00 & 23.63 & 0.00\\
Second expert alone & 0.39 & 0.00 & 25.10 & 0.00\\
Logit ensemble & 0.00 & 0.00 & 24.71 & 0.00\\
Serial AABB & 0.20 & 0.00 & 27.64 & 0.39\\
Native query, native return & 0.39 & 0.00 & 24.90 & 0.00\\
\midrule
Forward question, soft return & 41.31 & 8.59 & 82.81 & 57.42\\
\textbf{NLC + KM (soft)} & \textbf{46.39} & \textbf{8.59} & \textbf{88.09} & \textbf{62.89}\\
Native query, hard embeddings & 45.80 & 8.20 & 87.79 & 62.89\\
Native query, token IDs & 46.09 & 8.59 & 88.09 & 62.89\\
True intermediate in prefix & 50.49 & 11.33 & 92.68 & 74.22\\
\midrule
Text relay & 68.46 & 35.94 & 85.35 & 62.89\\
Soft return in query & 64.65 & 32.42 & 84.38 & 60.94\\
True intermediate in query & 88.67 & 61.72 & 99.51 & 98.05\\
\bottomrule
\end{tabular*}
\end{table}

\paragraph{Interpretation of the controls.}
In the factorial test, the native return averages the last states of $A$ and $B$ at step two, followed by two more steps of $B$. NLC + KM uses $A$'s vocabulary head and embedding table. We append the first soft embedding to the question embeddings and repeat the query to form the second. The two vectors replace the last two of eight visible space positions in $B$'s prefix after step one, leaving three receiver steps. The contrast thus compares complete return paths. Forwarding the question directly gives 41.31\% free-generation EM and the same joint success rate as NLC + KM.

Changing $B$ also changes the query. With $A$ fixed, the diagnostic intermediate prediction changes in 31 of 512 paired comparisons. The intervention measures each specialist's contribution across the full exchange.

\paragraph{Joint success under random assignment.}
We hold each group's predictions and targets fixed and independently permute the assignment of its four targets to the four expert pairings. A group can succeed only if its predictions reproduce the target set, in which case one of 24 assignments succeeds. For $K$ such groups the null count follows $\mathrm{Binomial}(K,1/24)$. NLC + KM has $K=22$ in free generation and $K=161$ with choices. All eligible groups align correctly in each setting. The corresponding null means are 0.36\% and 2.62\% of all groups (one-sided Monte Carlo $p=1/10{,}001$ for each, 10,000 draws).

\paragraph{Variation across questions.}
We bootstrap 10,000 paired samples of intact four-cell groups from the two test worlds. NLC + KM generates all four answers correctly for 6 of 128 questions in one world and 16 of 128 in the other. Each world contains 32 destination prefixes shared by four questions each. The intervals quantify variation across questions in these worlds.

\paragraph{Explicit decomposition.}
When the receiver gets a decomposed second-hop query, text relay achieves 68.46\% free-generation EM and soft embeddings achieve 64.65\%. Supplying the true entity in that query yields 88.67\%. These controls provide task structure absent from the original-question evaluation. Our protocol specifies the partner and query time.

\section{Specialist training and evaluation budgets}
\label{ap:training}
\paragraph{Choice specialists.}
The development stage used 64 questions per domain. We retained the original development decisions when replaying the four-task comparison. In the initial exploratory evaluation the law specialist improves on the base by 24.61 pp on CaseHOLD and on the science specialist by 7.81 pp (95\% CI $[1.56,14.06]$). On MedQA the medical specialist improves on the base by 2.34 pp ($[-3.91,8.59]$). We use the training domain to name a specialist even when it falls short of the strongest alternative on that domain.

\paragraph{Solution generation and truncation.}
We separately fine-tuned a mathematics specialist on NuminaMath-1.5 solutions.\footnote{\url{https://huggingface.co/datasets/project-numina/NuminaMath-1.5}} The passage-transfer comparison uses the original 100K checkpoint. On 64 development questions it scores 62.50\% at both 768 and 4,096 tokens, while the base improves from 56.25\% to 65.63\%.

\section{Message placement and evaluation controls}
\label{ap:material}

\begin{table}[htbp]
\centering\small
\caption{\textbf{Holding the message type fixed while changing its placement.} Two-token confirmation uses 128 questions across two worlds. A separate single-token world has 128 questions. Recovery of $y$ uses an auxiliary probe. Dashes denote unreported conditions.}
\label{tab:layout}
\begin{tabular*}{\linewidth}{@{\extracolsep{\fill}}lrrr@{}}
\toprule
& \multicolumn{2}{c}{Two-token entity} & Single token\\
\cmidrule(lr){2-3}
Interface & Recover $y$ (\%) & Predict $z$ (\%) & Predict $z$ (\%)\\
\midrule
Padded soft &73.44&67.19&82.03\\
Compact soft &75.00&75.00&88.28\\
Soft at query position &61.72&96.88&98.44\\
Text relay &63.28&97.66&98.44\\
Exact embedding &64.06&100.00&---\\
\bottomrule
\end{tabular*}
\end{table}

On 64 development items, we fixed the input length at 155 positions and supplied the true entity. Moving it from a distant slot to the query at the same injection depth raised accuracy from 53.13\% to 89.06\%. Matching depth as well raised it to 100\%. The separate confirmation in Table~\ref{tab:layout} uses short queries for the explicit second hop.

\paragraph{Candidate-set shortcut.}
In an earlier diagnostic with matched first tokens, only one candidate belonged to the receiver's learned output set on 62 of 64 questions. The receiver alone scored 98.44\%. We exclude this condition from the evidence for composition and prioritize free generation in the new factorial worlds.

\section{Transfer to natural-language benchmarks}
\label{ap:real}
\paragraph{Does vocabulary mediation help when there is no designated bridge entity?}
The synthetic experiments specify a short entity for the first lookup. In a benchmark question, a specialist may instead contribute evidence about several alternatives. We selected the science and law pair on 128 development questions and compared different return formats on the historical 480-question evaluation. This study uses its original batch layout. The matched replay in Section~\ref{sec:aggregation} is the reference for equal-budget claims.

Weighted native states outperform weighted soft embeddings by 34.79 pp ($[29.17,40.21]$) but trail the logit ensemble by 10.00 pp ($[-13.55,-6.04]$). Changing only the norm of native states reduces accuracy to 23.75\%. This sensitivity cautions against attributing the entire difference to the semantic content of the messages. Under the frozen configuration, the maximum expert weight averages 51.39\%, close to uniform weighting. The synthetic addressing experiment used a different relevance score, precluding a direct attribution to task type.

\paragraph{Does the system need both specialists on an individual item?}
One question survives a screen requiring a correct joint prediction, two incorrect isolated messages, and failure of each specialist run for eight steps. The science specialist at four steps and a logit ensemble also solve that question. After excluding items already solved by an individual four-step specialist, no question remains under this particular screen (0/480, Wilson 95\% CI $[0,0.79]$\%). This is a demanding behavioral criterion. It cannot rule out interaction on questions where other solution paths also succeed.

\paragraph{Why separate the benchmark and random-world conclusions?}
A four-task score rewards a system for preserving good decisions across inputs. A controlled chain asks whether a specific first lookup can serve as the input to a second. The same conversion can erase useful contextual information in the former and supply a missing entity in the latter. We therefore restrict the evidence for vocabulary-mediated composition to the controlled task and the equal-work aggregation comparison to the benchmark schedules.

\end{document}